\documentclass[letterpaper]{article} 
\usepackage{aaai2027}  
\usepackage[hyphens]{url}  
\usepackage{graphicx} 
\usepackage{natbib}  
\usepackage{caption} 
\usepackage{algorithm}
\usepackage{algorithmic}
\usepackage{amsmath}
\usepackage{amsfonts}
\usepackage{newfloat}
\usepackage{listings}
\DeclareCaptionStyle{ruled}{labelfont=normalfont,labelsep=colon,strut=off} 
\floatstyle{ruled}
\newfloat{listing}{tb}{lst}{}
\floatname{listing}{Listing}

\usepackage{booktabs}

\title{STREAM: Sentiment-Enhanced Dynamic Policy Optimization for Multimodal Early Depression Detection in Social Media Streams}
\author {
    Yixin Sun\textsuperscript{\rm 1},
    Bichen Wang\textsuperscript{\rm 1},
    Yufei Hou\textsuperscript{\rm 1},
    Weixiang Zhao\textsuperscript{\rm 1},
    Yu Zhang\textsuperscript{\rm 1},
    Yanyan Zhao\textsuperscript{\rm 1}\corresponding
}
\affiliations {
    \textsuperscript{\rm 1}Harbin Institute of Technology\\
    \{yxsun, bichenwang, yfhou, wxzhao, yyzhao\}@ir.hit.edu.cn\\
    zhang.yu@hit.edu.cn
}

\begin{document}

\maketitle

\begin{abstract}
Multimodal early depression detection (MEDD) from social media streams aims to identify depressed users as early as possible by chronologically observing their posted videos. Unlike static video-level depression detection, MEDD requires models to handle noisy longitudinal multimodal signals and dynamically decide whether to issue an alert or wait for further evidence. Existing methods usually rely on simple feature concatenation and timestep-wise supervised classification, leading to weak temporal user representations and myopic stopping decisions. In this paper, we propose \textbf{STREAM}, a \textbf{S}entiment-enhanced \textbf{T}emporal \textbf{R}einforcement learning framework for \textbf{EA}rly \textbf{M}ultimodal depression detection. STREAM first constructs a robust user-level representation via Emotion-Guided Cross-Attention, User-level Contrastive Learning, and a Causal and Early Bias Mask, which jointly enhance depression-related affective cues while reducing daily fluctuations. It then formulates MEDD as a sequential decision-making problem and employs Group Relative Policy Optimization to learn an explicit stopping policy that balances accuracy and earliness. Extensive experiments demonstrate that STREAM achieves the best accuracy–earliness trade-off among the compared methods. Attribution and psychiatrist analyses provide exploratory evidence that STREAM attends to meaningful early-stage depression behavioral cues.
\end{abstract}

\begin{links}
    \link{Code}{https://github.com/Syx1030/STREAM}
\end{links}

\section{Introduction}

\begin{figure}[h!]
\centerline{\includegraphics[width=0.8\linewidth]{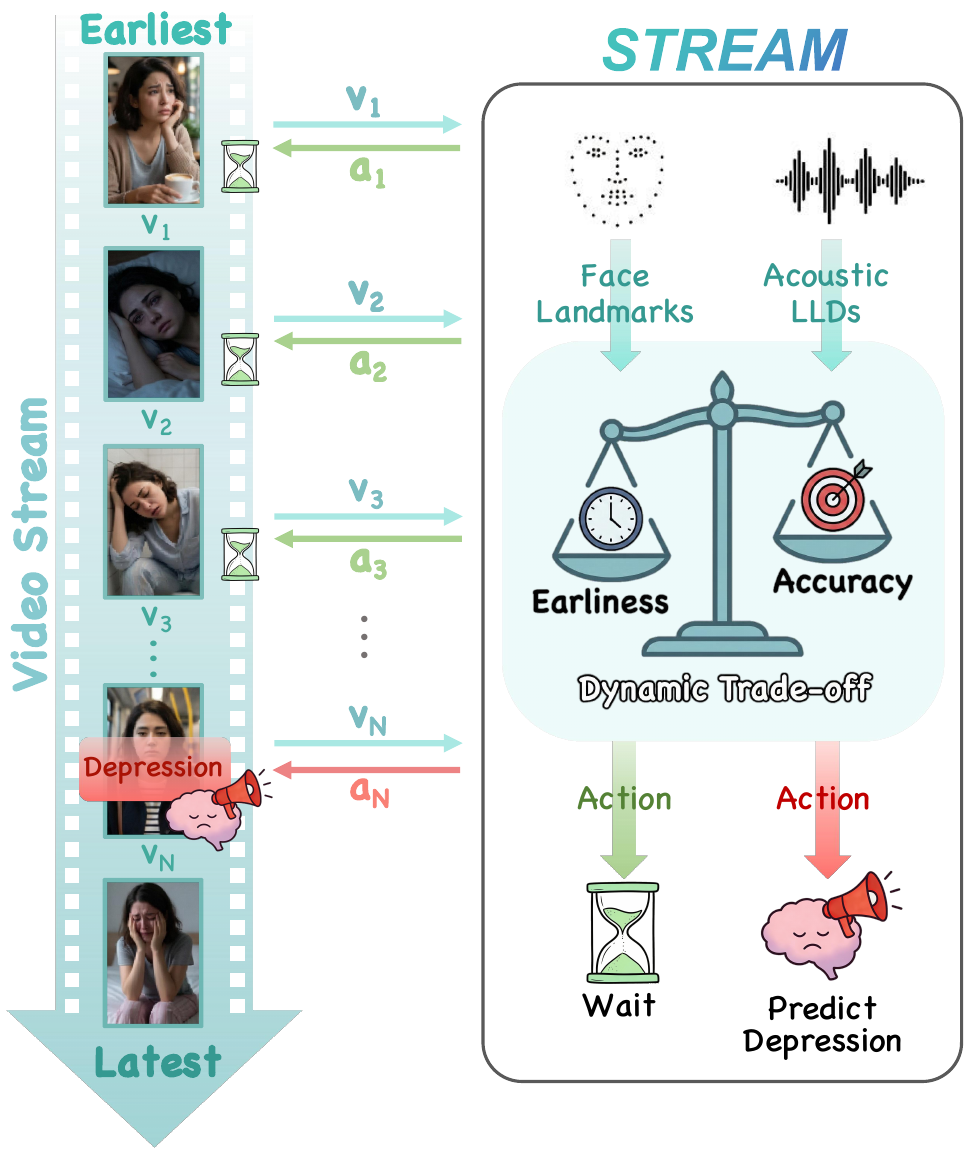}}
\caption{Illustration of the {MEDD} task. The left side displays a user's social media video stream in chronological order \textit{(Synthetic images for privacy)}. The core challenge lies in the dynamic \textbf{Trade-off} between detection earliness and accuracy. Utilizing non-verbal features, the model must decide at each timestep whether to \textbf{Wait} for more evidence or to \textbf{Predict Depression} immediately, aiming to enable timely intervention without compromising performance.}
\label{fig1}
\end{figure}


The global mental health crisis intensifies, with depression standing as the leading cause of disability worldwide~\cite{herrman2022time,friedrich2017depression}. Clinical practice indicates that timely intervention during the early stages of depression significantly improves patient prognosis and reduces suicide risk\footnote{\url{https://www.who.int/health-topics/depression}}. However, traditional diagnostic methods rely on subjective, face-to-face assessments that are ill-suited for large-scale early screening. Conversely, the widespread of short video streams (e.g., TikTok, Instagram) has fundamentally transformed how users document their psychological states. Unlike easily disguised text posts, these dynamic video streams offer a continuous narrative of daily life, unintentionally capturing progressive changes in non-verbal cues such as facial micro-expressions and vocal intonation, offering a novel avenue for objective mental health assessment~\cite{safa2022automatic,anshul2023multimodal}. Consequently, utilizing social media videos for multimodal early depression detection (MEDD) offers profound benefits at mental health resource routing and timely support.


Unlike video-level depression detection~\cite{yoon2022d}, which evaluates only a single video, MEDD simulates real-world social media monitoring scenarios, as illustrated in Figure~\ref{fig1}. It processes user video streams chronologically, determining at each timestep whether to issue an immediate alert or wait for further evidence. If the model predicts depression at any point, the process terminates immediately and labels the user as depressed; conversely, if the model chooses to ``wait" until all videos are observed, the user is classified as non-depressed. Inherently, this task centers on a dynamic \textbf{trade-off}: while waiting for additional time steps accumulates more evidence and typically enhances prediction accuracy, it unavoidably comes at the expense of detection earliness.


As this research area remains in its early stages, current MEDD solutions primarily rely on migrating static video-level detection methods, treating the complex longitudinal data stream as a flat concatenation of raw features. The limitations manifest in two dimensions: \textbf{Multimodal Temporal Encoding} and \textbf{Dynamic Stopping Decision}. \textbf{1)} For video-level encoding, they directly rely on low-level non-verbal signals~\cite{zhou2022tamfn,haque2025mmfformer}, which are semantically sparse. At the user-level, the standard practice of simple sequence concatenation struggles with intra-user daily fluctuations and severe environmental noise, failing to construct a temporally robust user encoding~\cite{wang2025beyond}. \textbf{2)} In terms of stopping decision, these supervised models lack a dynamic stopping mechanism. They implicitly assume that features at each time step contain sufficient information for classification, forcing the model to fit final labels at every timestep. This short-sighted, single-step optimization overfits early noise rather than dynamically balancing evidence accumulation and detection earliness.

To this end, we propose \textbf{STREAM}, a \textbf{S}entiment-enhanced \textbf{T}emporal \textbf{R}einforcement learning framework for \textbf{EA}rly \textbf{M}ultimodal depression detection. STREAM is designed around a two-stage principle: before making a stopping decision, the model must first obtain a reliable and temporally stable representation of the user's mental state; based on this representation, it then learns when to stop through explicit policy optimization. Specifically, we introduce an Emotion-Guided Cross-Attention mechanism, which uses high-level emotion embeddings as semantic queries to retrieve depression-related audio-visual evidence and suppress irrelevant noise. We further employ User-level Contrastive Learning to reduce intra-user variance across daily videos, together with a Causal and Early Bias Mask to encourage earlier yet causally valid decision boundaries. On top of this temporally stable user representation, we formulate MEDD as a sequential decision-making problem and integrate Group Relative Policy Optimization (GRPO). Driven by a trade-off reward function, STREAM directly optimizes the final utility of each stopping trajectory, allowing the model to wait when evidence is ambiguous and alert once sufficient depressive cues emerge, instead of fitting the final label at every timestep. In summary, STREAM substantially pushes the Pareto frontier of detection earliness and accuracy, providing a practical approach for early depression screening on social media. Our contributions are as follows:


\begin{itemize}
\item We propose STREAM, a sentiment-enhanced temporal reinforcement learning framework to dynamically trade-off between detection accuracy and earliness.
\item We conduct extensive experiments, showing that STREAM consistently outperforms existing methods in both accurate and timely alerting.
\item We conduct interpretability analyses and human evaluations, providing evidence that STREAM captures behaviorally meaningful cues associated with early-stage depression.
\end{itemize}

\section{Related Work}
\subsection{Early Depression Detection}
Early Depression Detection (EDD) is formally established alongside the Early Risk Detection Error ($\textrm{erde}_o$) metric~\cite{losada2016test}. To better address the trade-off between latency and precision, the $\textrm{F}_\textrm{latency}$ metric~\cite{sadeque2018measuring} is introduced as a more comprehensive evaluation standard. After that, \textbf{text-based EDD} methodologies have gradually matured. STATENet~\cite{sawhney2020time} utilizes a time-aware Transformer to model irregular intervals between user posts. Enhancing both interpretability and efficiency, the Psychiatric Scale Guided approach~\cite{zhang2022psychiatric} screens risky posts based on clinical symptoms using an evolving queue algorithm. ESDM~\cite{wang2024esdm} incorporates a dedicated module to determine the optimal classification moment and optimizes an early detection loss function to balance earliness and accuracy. RISE~\cite{soun2024rise} employs hyperbolic internal classifiers with an early-exit mechanism. 

Recently, researchers have shifted attention toward \textbf{Multimodal EDD}, leveraging non-verbal behavioral signals that are more objective and privacy-preserving than textual content. In this direction, MUD3~\cite{wang2025beyond} has been introduced as the only publicly available dataset specifically designed for the MEDD task. However, despite the availability of this benchmark, specialized MEDD methodologies remain largely underexplored.

\subsection{Multimodal Video-Level Depression Detection}

The domain of in-the-wild video-level depression detection is formally established with the release of the D-Vlog dataset~\cite{yoon2022d}, which sets a benchmark for analyzing depression signals in user-generated content using acoustic and visual descriptors. Building upon this foundation, subsequent studies focus on capturing complex temporal dynamics and multimodal interactions. For instance, TAMFN~\cite{zhou2022tamfn} introduces a time-aware attention fusion network to effectively model global temporal information and integrate audio-visual features. DepMSTAT~\cite{tao2024depmstat} employs a spatio-temporal attentional transformer to capture long-range dependencies and spatial correlations within the data. To address data scarcity, MDDformer is proposed alongside the large-scale LMVD dataset~\cite{he2025lmvd}. Reading Between the Frames~\cite{gimeno2024reading} integrates high-level cues such as gaze and blinking into a flexible temporal model to mitigate noise in wild videos. Most recently, STE-Mamba~\cite{lin2025ste} leverages the Mamba architecture to efficiently ensemble spatio-temporal information with reduced computational overhead.

Despite these advances in feature representation and spatio-temporal modeling, they predominantly operate under a static full-observation paradigm, rendering them unsuitable for dynamic monitoring in real-world scenarios.

\begin{figure*}[t]
\centerline{\includegraphics[width=1.0\linewidth]{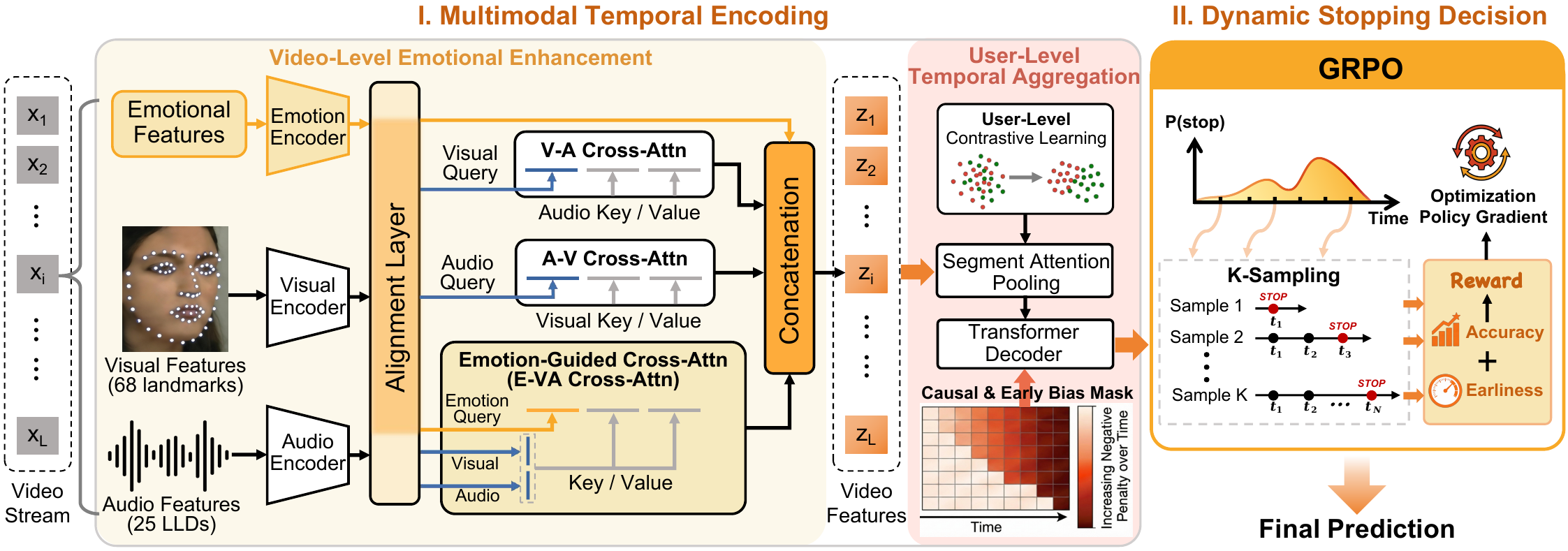}}
\caption{Overview of the \textbf{STREAM} framework. (I) \textbf{Multimodal Temporal Encoding:} Multimodal inputs are aligned and enhanced via emotion-guided cross-attention to construct discriminative video-level features. We then employ a user-level contrastive learning module for consistency, while utilizing a transformer decoder with a causal and early bias mask to enhance earliness. (II) \textbf{GRPO-driven Dynamic Stopping Decision:} The model learns an autonomous stopping policy by sampling multiple decision trajectories and optimizing a trade-off reward to balance classification accuracy with early detection efficiency.}
\label{fig2}
\end{figure*}

\section{Proposed Method}

\subsection{Task Formulation}

Following the MEDD task formulation introduced alongside the MUD3 benchmark~\cite{wang2025beyond}, we define the task as follows. For each user, the input consists of a temporal sequential stream of multimodal data, ordered from the earliest moment $1$ to the latest $L$. We denote this sequence as $X= \{\mathbf{x}_1, \mathbf{x}_2, \dots, \mathbf{x}_L\}$, where $L$ represents the maximum length of the sequence. 
The objective is to determine the depression status $y \in \{0, 1\}$ (1 for depressed, 0 for non-depressed) of the user as early as possible. At each time step $t$, the model observes the chronological sequence $X_{1:t}$ and makes a decision $d_t$ to either predict depression or wait for more data:
\begin{equation}
    d_t = f(X_{1:t}) \in \{\text{Predict Depression}, \text{Wait}\}
\end{equation}
Once the decision to ``Predict Depression" is triggered at any time step, the observation process terminates immediately, and the user is classified as depressed. Conversely, if the model continues to ``Wait" until the sequence is fully traversed without triggering ``Predict Depression", the user is labeled as non-depressed. Formally, the final predicted label $\hat{y}$ is defined as:
\begin{equation}
    \hat{y} =
    \begin{cases} 
      1 & \text{if } \exists t \in [1, L] \text{ s.t. } d_t = \text{Predict Depression} \\
      0 & \text{otherwise}
    \end{cases}
\end{equation}

\subsection{Multimodal Temporal Encoding}

Effective dynamic decision-making relies on high-quality feature encoding. Therefore, the core objective of the Multimodal Temporal Encoding module is to encode noisy, low-level raw features into robust and discriminative user representations. We achieve this through two hierarchical encoding steps: Video-Level Emotional Enhancement and User-Level Temporal Aggregation.

\subsubsection{Video-Level Emotional Enhancement.}
The MEDD dataset consists of low-level facial landmarks and acoustic descriptors, which are semantically sparse and lack the ability to directly represent the underlying psychological cues of depression. To address this, we draw inspiration from the key nature of the disorder: depression is defined as a mental disorder characterized by persistent low mood, loss of interest or pleasure, and reduced energy~\cite{world1992icd}, with its core pathology closely linked to \textbf{Emotion}.

Therefore, we propose an \textbf{Emotion-Guided Cross-Attention} mechanism where the high-level emotion embedding serves as the query to retrieve supportive physical evidence from the audio-visual features. This mechanism not only enhances depression cues but also filters irrelevant noise from physical signals. Specifically, we utilize the large-scale emotion recognition dataset MAFW~\cite{liu2022mafw} to extract audio-visual features aligned with the MEDD dataset and pre-train a multimodal cross-attention transformer. This model is then used to generate 256-dimensional high-level emotional embeddings for the MEDD dataset, serving as the emotional features for the STREAM model.

As shown in Figure~\ref{fig2}, we encode the raw features of three modalities with the transformer encoder. Let $\mathbf{m}_t \in \mathbb{R}^{d_{m}}$ represent the encoded feature vector of modality $m \in \{v, a, e\}$ at the $t$-th time step. To ensure semantic consistency across heterogeneous modalities, we then map each encoded modality $\mathbf{m}_t$ into a unified latent subspace:
\begin{equation}
    \mathbf{H}_t^m = \textrm{ReLU}\left(\textrm{LN}\left(\mathbf{W}_m \cdot \mathbf{m}_t + \mathbf{b}_m\right)\right)
\end{equation}
where $\mathbf{W}_m$ and $\mathbf{b}_m$ are learnable projection parameters, and $\textrm{LN}$ denotes Layer Normalization. This yields aligned representations $\mathbf{H}^v$, $\mathbf{H}^a$, and $\mathbf{H}^e$. Specifically, $\mathbf{H}_t^m$ denotes the complete modal feature matrix of the $t$-th video, consisting of a sequence of frame-level tokens.

To capture the correlation between physical behaviors, we employ bidirectional cross-attention between visual and acoustic features:
\begin{align}
    \mathbf{H}_t^{v \leftarrow a} &= \textrm{MHA}\left(\mathbf{H}_t^v, \mathbf{H}_t^a, \mathbf{H}_t^a\right) \\
    \mathbf{H}_t^{a \leftarrow v} &= \textrm{MHA}\left(\mathbf{H}_t^a, \mathbf{H}_t^v, \mathbf{H}_t^v\right)
\end{align}
where $\mathrm{MHA}(\cdot)$ denotes Multi-Head Attention. To ground high-level emotional semantics in physical reality, we treat the emotion embedding $\mathbf{H}_{t}^{e}$ as the query and use the physical features as keys and values to retrieve supporting evidence from the concatenated physical features:
\begin{equation}
\mathbf{H}_t^{e \leftarrow \{v,a\}} = \text{MHA}(\mathbf{H}_t^e, [\mathbf{H}_t^v ; \mathbf{H}_t^a], [\mathbf{H}_t^v ; \mathbf{H}_t^a])
\end{equation}
Finally, we fuse the cross-modal outputs with the original emotion prior and apply an attention pooling layer to obtain the video-level feature encoding $\mathbf{z}_i$:
\begin{equation}
    \mathbf{H}_t = \textrm{Concat}\left(\mathbf{H}_t^{v \leftarrow a}, \mathbf{H}_t^{a \leftarrow v}, \mathbf{H}_t^{e \leftarrow \{v,a\}}, \mathbf{H}_t^e\right)
\end{equation}
\begin{equation} \mathbf{z}_t = \textrm{AttnPool}\left(\mathbf{H}_t\right) \end{equation}


\subsubsection{User-Level Temporal Aggregation.}
For the MEDD task, aggregating sequential video-level encodings in a manner beneficial to early detection decisions is challenging, since social media videos typically span a long temporal range and contain severe environmental noise, making it difficult to maintain consistent user representations. We thus introduce a \textbf{User-Level Contrastive Learning} objective to enhance intra-user consistency by clustering video encodings from the same user while separating those from different identities. Formally, given a batch of $B$ videos, let $\mathbf{z}_i$ and $u_i$ denote the feature and user identity for the $i$-th video, and use $\tilde{\mathbf{z}}_i$ to denote the $L_2$-normalized feature. The set of positive samples belonging to the same user $u_i$ is defined as $\mathcal{S}(i) = \{s\mid u_{s} = u_i, s \neq i\}$. The objective function is formulated as:
\begin{equation}
\mathcal{L}_\textrm{CL} = - \sum_{i=1}^{B} \frac{1}{|\mathcal{S}(i)|} \sum_{s \in \mathcal{S}(i)} \textrm{log} \frac{\textrm{exp}(\tilde{\mathbf{z}}_i \cdot \tilde{\mathbf{z}}_{s} / \tau)}{\sum_{k=1, k \neq i}^{B} \textrm{exp}(\tilde{\mathbf{z}}_i \cdot \tilde{\mathbf{z}}_k / \tau)}
\end{equation}
where $\tau$ is a temperature. By minimizing $\mathcal{L}_\textrm{CL}$, the model learns to mitigate intra-user variance caused by environmental noise, leading to more robust user-level embeddings.

Furthermore, to capture the temporal progression of depression cues, we employ a user-level transformer decoder equipped with a \textbf{Causal \& Early Bias Mask} to enforce temporal causality and emphasize early signals. In Figure~\ref{fig2}, this mechanism modulates the self-attention scores via a composite mask matrix $\mathbf{M}$, where the entry $\mathbf{M}_{t,j}$ corresponding to the query at step $t$ and key at step $j$ is defined as:
\begin{equation}
\mathbf{M}_{t,j} = 
\begin{cases} 
-\infty & \text{if } j > t \quad (\text{Causal Constraint}) \\
-\lambda_{\text{early}} \cdot j & \text{if } j \leq t \quad (\text{Early Bias})
\end{cases}
\end{equation}
The decoder outputs a contextualized representation at each time step $t$, which aggregates historical information $Z_{1:t}$ under the influence of the learnable early bias penalty $\lambda_{\text{early}}$. By penalizing late time steps, this bias suppresses the model's tendency to over-focus on recent context and encourages the attention to critical signals from the initial phase for earlier detection. Ultimately, through this two-stage hierarchical encoding process, we construct emotion-enriched and temporally robust feature encodings, effectively empowering the downstream early detection decisions.

\subsection{GRPO-driven Dynamic Stopping Decision}

To address the dynamic trade-off between earliness and accuracy, STREAM introduces the GRPO mechanism into decision making. Unlike traditional methods that rely on fixed thresholds, GRPO enables the model to learn an autonomous stopping policy, which dynamically decides whether to halt and predict or continue observing based on the accumulation of multimodal evidence.

Given the user-level output at step $t$, the model computes a halting probability $p_t \in [0, 1]$ via a projection head followed by a sigmoid activation. Consequently, the probability of continuing to wait is $1 - p_t$. A decision trajectory can either terminate at step $t\in[1, L]$ (predicting depression) or complete the entire sequence (predicting non-depression), denoted as the virtual step $t=L+1$. Therefore, the probability distribution of the stopping time $T$ over the extended space $\{1, \dots, L, L+1\}$ is defined as:
\begin{equation}
    P(T=t) = 
    \begin{cases} 
      p_t \cdot \prod_{j=1}^{t-1} (1 - p_j) & 1 \le t \le L \\
      \prod_{j=1}^{L} (1 - p_j) & t = L+1
    \end{cases}
\end{equation}

Instead of greedily selecting the most probable timestamp, we employ \textbf{Group Sampling} to explore the decision space. For each input, we sample $K$ stopping times $\{t_1,\dots,t_K\}$ from the frozen behavior policy $\pi_{\theta_{\mathrm{old}}}(t\mid X)=P_{\theta_{\mathrm{old}}}(T=t\mid X)$. The predicted label $\hat{y}_{t_k}$ for a sampled stopping time $t_k$ is:
\begin{equation}
\hat{y}_{t_k} = \mathbb{I}(t_k \le L)
\end{equation}
To guide the policy towards both accuracy and earliness, we design a \textbf{trade-off reward} $R(t_k)$:
\begin{equation}
    R(t_k) = 
    \begin{cases} 
      \lambda_{\text{acc}} + (1 - \lambda_{\text{acc}}) \cdot (1 - \frac{t_k}{L}) & \text{if } \hat{y}_{t_k} = y = 1 \\
      \lambda_{\text{acc}} & \text{if } \hat{y}_{t_k} = y = 0 \\
      -\gamma & \text{if } \hat{y}_{t_k} \neq y
    \end{cases}
\end{equation}
This reward explicitly encourages STREAM to stop as early as possible for depressed users and avoid false alarms.

\begin{table*}[t]
    \centering
    \setlength{\tabcolsep}{8pt} 
    \begin{tabular}{lcccccc}
        \toprule
        \textbf{Models} & \textbf{F\textsubscript{latency}} ($\uparrow$) & \textbf{Accuracy} ($\uparrow$) & \textbf{Recall} ($\uparrow$) & \textbf{Precision} ($\uparrow$) & \textbf{erde\textsubscript{5}} ($\downarrow$) & \textbf{erde\textsubscript{10}} ($\downarrow$) \\
        \midrule
        BiLSTM & 0.6553 & 0.5303 & \textbf{1.0000} & 0.4918 & 0.2481 & 0.2276 \\
        Transformer & 0.6747 & 0.5909 & 0.9333 & 0.5283 & \underline{0.2309} & \underline{0.2137} \\
        Depression Detector & 0.6667 & 0.5758 & 0.9333 & 0.5185 & 0.2475 & 0.2264 \\
        TAMFN & 0.6745 & \underline{0.6667} & 0.8334 & \underline{0.6123} & 0.2707 & 0.2279 \\
        STE-Mamba & 0.6444 & 0.5152 & \underline{0.9667} & 0.4833 & 0.2522 & 0.2294 \\
        DepMamba & \underline{0.6824} & 0.5909 & \underline{0.9667} & 0.5273 & 0.2588 & 0.2179 \\
        MMFformer & 0.6705 & 0.6212 & 0.8667 & 0.5592 & 0.2583 & 0.2360 \\
        \midrule
        \textbf{STREAM (Ours)} & \textbf{0.7509} & \textbf{0.7242} & 0.9156 & \textbf{0.6419} & \textbf{0.2119} & \textbf{0.1866} \\
        \bottomrule
    \end{tabular}
    \caption{Performance comparison between STREAM and baseline methods. In addition to the early detection metrics, accuracy, recall, and precision follow standard definitions. We report the baseline results obtained with the optimal stopping threshold.}
    \label{main_result}
\end{table*}

These rewards are normalized within the group to obtain relative advantages: \begin{equation} \hat{A}_k=\operatorname{stopgrad}\left(\frac{R(t_k)-\mu_R}{\sigma_R+\epsilon_A}\right),\quad \mu_R=\frac{1}{K}\sum_{j=1}^{K}R(t_j)
\end{equation} where $\sigma_R$ is the standard deviation of the group rewards. 

We define $r_k(\theta)=\pi_\theta(t_k\mid X)/\pi_{\theta_{\mathrm{old}}}(t_k\mid X)$ and $\bar r_k(\theta)=\operatorname{clip}(r_k(\theta),1-\epsilon,1+\epsilon)$. The stopping policy is optimized by
\begin{equation}
\mathcal{L}_{\textrm{GRPO}}
=-\frac{1}{K}\sum_{k=1}^{K}
\min\!\left(r_k\hat{A}_k,\bar r_k\hat{A}_k\right)
\end{equation}
The group-relative advantages reinforce stopping decisions with above-average rewards and suppress inferior decisions without requiring a learned value network. The overall training objective is:
\begin{equation}
\mathcal{L}_{\textrm{Total}}
=
\mathcal{L}_{\textrm{GRPO}}
+
\lambda_{\textrm{CL}}\mathcal{L}_{\textrm{CL}},
\end{equation}
The two objectives are jointly optimized to learn a robust temporal representation while improving the accuracy--earliness trade-off of the stopping policy.

\section{Experiments}

\subsection{Experimental Setup}
\paragraph{Dataset.}
Currently, only the MUD3 dataset~\cite{wang2025beyond} supports the MEDD task. This dataset comprises the complete video histories of 291 depressed and 360 non-depressed users collected from TikTok. Each user has 294 videos on average, with a typical time span of 1–3 years, which sufficiently meets the requirements for early detection tasks. To ensure user privacy, only 136-dimensional facial landmark coordinates extracted by dlib~\cite{king2009dlib} and 25-dimensional LLDs extracted by openSMILE~\cite{eyben2010opensmile} are released. MUD3 is split into training, validation, and test sets at a ratio of 8:1:1.

\paragraph{Baselines.}

Due to the lack of specialized MEDD algorithms, we select advanced multimodal video-level detection methods as baselines and adapt them to the early detection setting by incorporating hierarchical temporal aggregation~\cite{wang2025beyond}, time-penalized loss, and threshold-based stopping strategy~\cite{zhang2022psychiatric}. Specifically, the stopping threshold is traversed over the range from 0.1 to 1.0, and the optimal threshold for each baseline is selected based on its validation performance. The baseline methods are as follows:

\begin{itemize} 
\item \textbf{BiLSTM}~\cite{huang2015bidirectional}: Use a Bi-LSTM with an attention mechanism to aggregate information.
\item \textbf{Transformer}~\cite{vaswani2017attention}: Similar to the above, we use a Transformer to aggregate temporal information.
\item \textbf{Depression Detector}~\cite{yoon2022d}: Employ cross-attention Transformer to align the multimodal features.
\item \textbf{TAMFN}~\cite{zhou2022tamfn}: TAMFN integrates global-aware temporal modeling, intermediate cross-modal interaction, and time-aware attention fusion.
\item \textbf{STE-Mamba}~\cite{lin2025ste}: STE-Mamba employs a Mamba-based architecture to capture and integrate long-range spatial and temporal information.
\item \textbf{DepMamba}~\cite{ye2025depmamba}: DepMamba uses hierarchical Mamba modeling and progressive SSM-based fusion to integrate intermodal and intramodal information.
\item \textbf{MMFformer}~\cite{haque2025mmfformer}: MMFformer combines transformer-based audiovisual encoding with late and intermediate cross-modal fusion.
\end{itemize}
By incorporating two classic models and five advanced multimodal depression detection methods, we establish sufficient baselines to evaluate the effectiveness of our proposed framework.

\paragraph{Implementation Details.}

For model training, we use the Adam optimizer with a learning rate of $1\times10^{-5}$ and set the contrastive learning temperature parameter $\tau$ to 0.1. Based on validation performance, we set the trade-off reward coefficient $\lambda_{\textrm{acc}}=0.8$, $K=8$, $\epsilon=0.25$, $\epsilon_A=10^{-8}$, and $\lambda_{\textrm{CL}}=0.2$. In our experiments, we conduct runs using 3 independent random seeds and report the averaged results. The model with the highest validation score over 30 epochs is selected for testing. All experiments are conducted on an A100 40GB PCIe GPU. See \textbf{Appendix 1} for further details.

\paragraph{Evaluation Metrics.}
In this study, we evaluate performance using two widely adopted standard metrics for early depression detection: Early Risk Detection Error ($\textrm{erde}_o$)~\cite{losada2016test} and Latency-weighted F1 ($\textrm{F}_\textrm{latency}$)~\cite{sadeque2018measuring}. The $\textrm{erde}_o$ metric assesses the latency-weighted error of a binary decision $d$ at a specific decision point $k$. It penalizes late true positive predictions using a monotonically increasing cost function $lc_o(k)$. The parameter $o$ (typically set to 5 or 10) controls the ``deadline" after which the latency cost grows rapidly. However, $\textrm{erde}_o$ has been criticized for its reliance on multiple manually tuned parameters and abrupt transitions. Therefore, we also introduce $\textrm{F}_\textrm{latency}$, which integrates $\textrm{F}_1$ with a latency penalty. The formulas for these two metrics are given in \textbf{Appendix 2}.

\begin{table*}[t]
    \centering
    \setlength{\tabcolsep}{8pt} 
    
    \begin{tabular}{lcccccc}
        \toprule
        \textbf{Variants} & \textbf{F\textsubscript{latency}} ($\uparrow$) & \textbf{Accuracy} ($\uparrow$) & \textbf{Recall} ($\uparrow$) & \textbf{Precision} ($\uparrow$) & \textbf{erde\textsubscript{5}} ($\downarrow$) & \textbf{erde\textsubscript{10}} ($\downarrow$) \\
        \midrule
        Base (GRPO+CrossAttn) & 0.7201 & 0.6818 & 0.9000 & 0.6113 & 0.2297 & 0.2077 \\
        w/o Contrastive Learning & 0.7294 & 0.7111 & 0.8622 & 0.6412 & 0.2165 & 0.1902 \\
        w/o Early Bias & 0.7373 & 0.7202 & 0.9022 & 0.6452 & 0.2286 & 0.1947 \\
        w/o Emotion-Guided & 0.7395 & 0.7222 & 0.8800 & \textbf{0.6480} & 0.2124 & 0.1867 \\
        \midrule
        \textbf{STREAM (Full)} & \textbf{0.7509} & \textbf{0.7242} & \textbf{0.9156} & 0.6419 & \textbf{0.2119} & \textbf{0.1866} \\
        \bottomrule
    \end{tabular}
    \caption{Ablation study of different components in our proposed model, where CrossAttn denotes Audio-Visual Cross Attention.}
    \label{ablation_study}
\end{table*}

\begin{figure*}[h!]
\centerline{\includegraphics[width=1.0\linewidth]{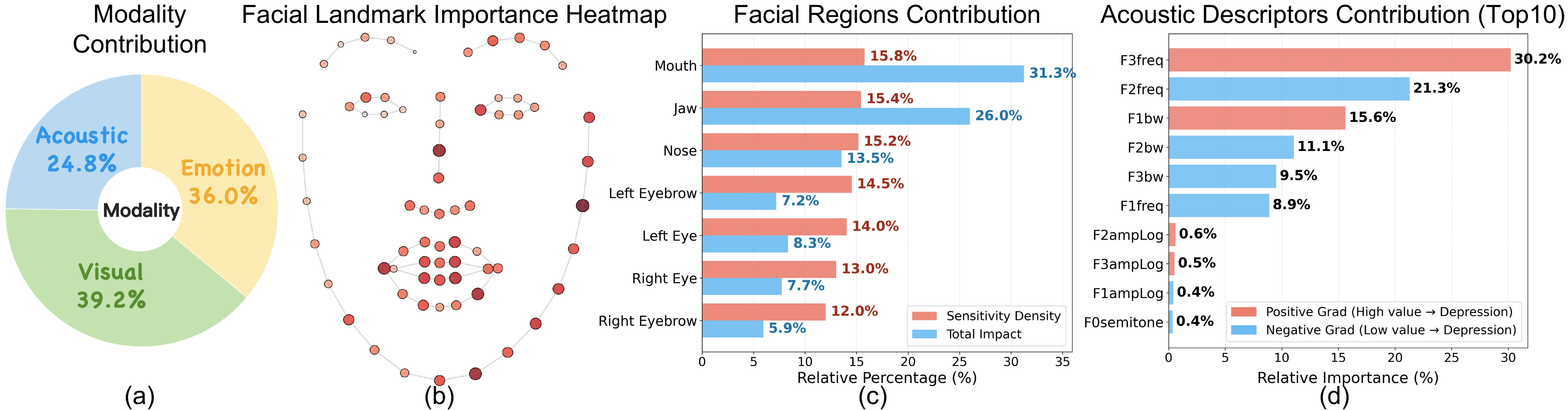}}
\caption{Visualization of multimodal interpretability analysis. (a) Global contribution ratios of the visual, acoustic, and emotional modalities. (b) Spatial heatmap visualizing the importance weights of facial landmarks. (c) Facial region-level aggregation contrasting Total Impact (cumulative attribution) and Sensitivity Density (average importance per landmark). (d) Top-10 contributing acoustic descriptors ranked by importance, where bar colors indicate the gradient direction.}
\label{fig3}
\end{figure*}

\subsection{Main Results}

The main performance comparison is presented in Table~\ref{main_result}. Overall, STREAM consistently outperforms the baseline methods on both conventional classification metrics and specialized early detection metrics. In particular, STREAM improves $\textrm{F}_\textrm{latency}$ by 6.85 points and accuracy by 5.75 points over the second-best methods, demonstrating a substantially better balance between detection accuracy and timeliness. STREAM also achieves the lowest $\textrm{erde}_5$ and $\textrm{erde}_{10}$ scores, further confirming its ability to identify at-risk individuals earlier without sacrificing predictive performance. Moreover, while retaining a high recall, STREAM increases precision to 0.6419, indicating that its performance gains stem from more robust and discriminative representations rather than a bias toward predicting the positive class.



\subsection{Ablation Study}
To evaluate the contribution of each component in STREAM, we conduct a comprehensive ablation study, with the results reported in Table~\ref{ablation_study}. We first compare the GRPO-based base variant with the Depression Detector reported in Table~\ref{main_result}. These two models employ the same cross-attention Transformer architecture, while the Depression Detector relies on supervised classification without a dynamic reinforcement learning stopping policy. Introducing GRPO yields a 5.34 points improvement in $\textrm{F}_{\textrm{latency}}$, indicating that the RL stopping policy provides a more favorable trade-off between accuracy and earliness. Additional comparisons with alternative reinforcement learning methods are provided in \textbf{Appendix 3}, where GRPO achieves the best overall performance.


Building on the GRPO-based architecture, we further examine the contributions of User-Level Contrastive Learning, Early Bias, and Emotion-Guided Cross Attention. Removing any of these components degrades the overall performance relative to the full model. In particular, excluding User-Level Contrastive Learning reduces accuracy and $\textrm{F}_{\textrm{latency}}$ to 0.7111 and 0.7294, respectively, indicating that user-level feature consistency contributes to stable and accurate detection. Removing Early Bias increases both ERDE scores, confirming its role in encouraging earlier decisions. Likewise, removing Emotion-Guided Cross-Attention leads to declines in both earliness and accuracy metrics, underscoring the important role of emotional features in capturing latent pathological patterns and enhancing sensitivity to early signals. Overall, the full STREAM achieves the best performance, demonstrating that the three components jointly improve the balance between predictive performance and detection earliness.


\section{Interpretability and Human Analysis}

Given the high sensitivity of mental health screening, performance metrics alone are insufficient to establish model trustworthiness. We therefore examine whether STREAM captures clinical \textbf{depression-related multimodal cues} and whether its early decisions are consistent with the screening judgments of \textbf{psychiatric experts}.



\subsection{Modal Interpretability Analysis}
To interpret the contribution of multimodal features to the depression detection decision, we employ the Integrated Gradients (IG) method~\cite{sundararajan2017axiomatic}. IG is an axiomatic attribution technique that satisfies the properties of completeness and sensitivity. By accumulating gradients along a linear path from a zero baseline to the input, IG assigns attribution scores to features. We aggregate the absolute values of these scores to quantify the relative importance of each modality.

As shown in Figure~\ref{fig3}(a), the visual, emotional, and acoustic modalities contribute 39.2\%, 36.0\%, and 24.8\%, respectively. The substantial contribution of the emotional modality validates the significance of incorporating it into our framework. The lower acoustic contribution aligns with the nature of social media streams where users frequently use background music or exhibit sparse vocalization. In such scenarios, STREAM exhibits strong adaptability by dynamically re-calibrating modality weights based on signal reliability.

The facial attribution results in Figure~\ref{fig3}(b) reveal that the model assigns greater importance to the left hemiface, particularly around the mouth, cheek, and eyebrow regions. This asymmetry is consistent with established neuropsychological research that the left side of the face, controlled by the right cerebral hemisphere, conveys emotional expressions more strongly~\cite{sackeim1978emotions,borod1998right}. Our model successfully captures this underlying biological pattern, automatically modulating the facial attention distribution. 

Region-level facial analysis in Figure~\ref{fig3}(c) shows that the mouth has the highest total contribution, consistent with depression-related cues such as drooping mouth corners and reduced lip movement~\cite{ekman2003unmasking}. The fact that the jaw ranks second suggests that the model successfully leverages global coordinate shifts of the jawline to detect head pose changes, particularly the bowed-head postures typical of depression~\cite{michalak2009embodiment}. Although the left eyebrow contains fewer landmarks and thus has a lower total impact, its high sensitivity density indicates that subtle brow movements, such as furrowing, remain informative for depression detection.

Figure~\ref{fig3}(d) presents the most influential acoustic descriptors. Specifically, a high F3 frequency is associated with tense phonation, whereas a low F2 frequency suggests a more retracted tongue position~\cite{laver1980phonetic}. A high F1 bandwidth indicates weak vocal-tract resonance and a duller voice, while a low F1 frequency reflects limited jaw opening. Together, these features suggest altered articulation characterized by slowed speech and articulatory hypokinesia related to psychomotor retardation~\cite{mundt2012vocal}.

\subsection{Human-Model Decision Analysis}

To examine the clinical plausibility, we further compare STREAM with \textbf{five psychiatrists} from a specialized psychiatric hospital using video streams from 30 depressed users in the MUD3 test set, with each user having between 105 and 360 videos. The experts independently viewed each user's videos in chronological order and marked the earliest point at which they could confidently identify depression. They also recorded the behavioral cues supporting their decisions. The psychiatrists achieved a mean pairwise Pearson correlation of 0.73. The use of the MUD3 test set was formally authorized through a signed data-use agreement, and the expert evaluation was conducted in strict accordance with our Institutional Review Board (IRB) guidelines. Further ethical details are provided in \textbf{Appendix 5}.

\begin{figure}[t]
\centering
\includegraphics[width=0.8\linewidth]
{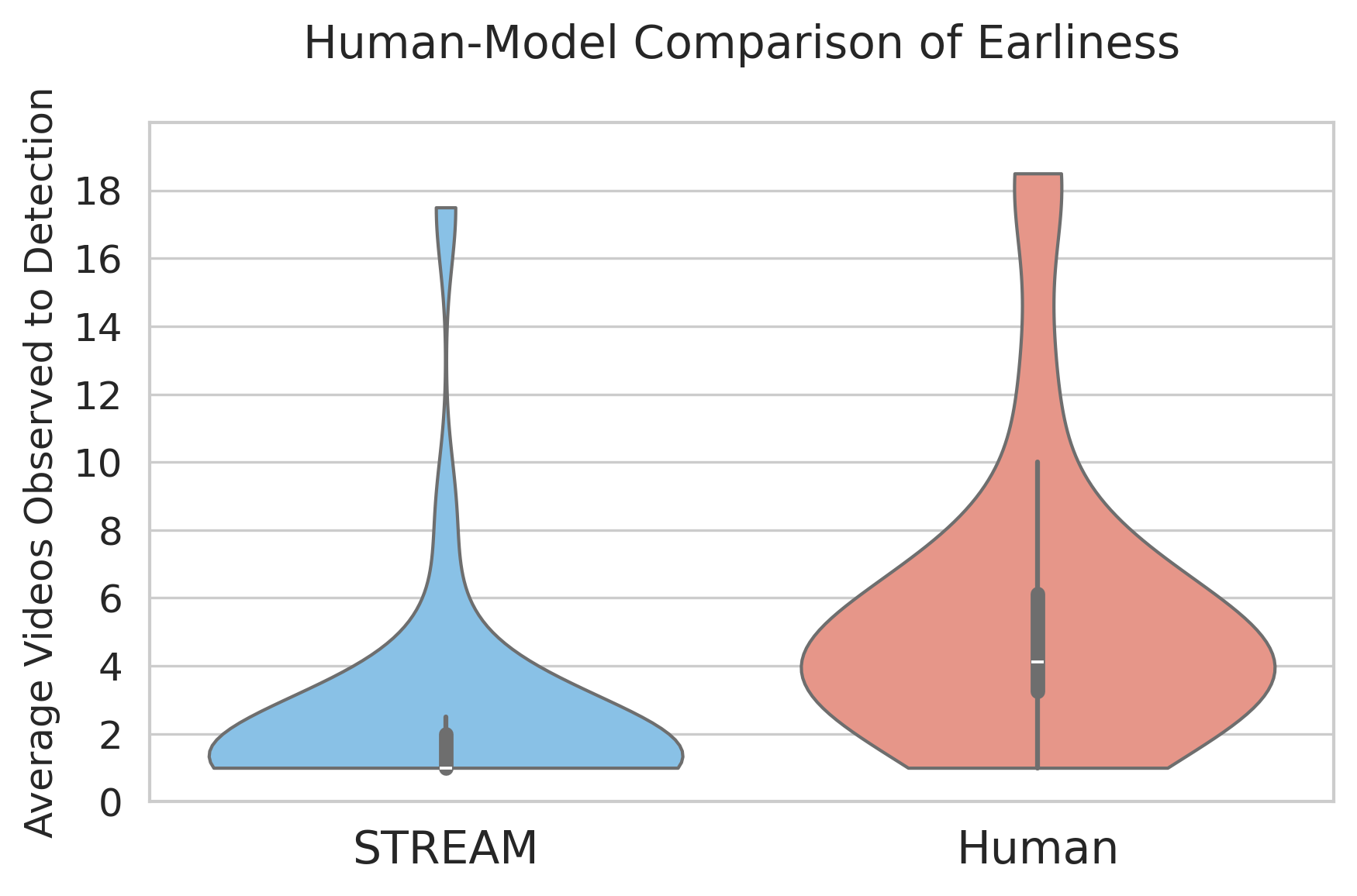}
\caption{Distribution of the number of videos observed by STREAM and experts before triggering depression detection.}
\label{fig:earliness}
\end{figure}

\paragraph{Detection Earliness.}
Figure~\ref{fig:earliness} compares the number of videos observed before a decision is triggered. Human results are averaged across the five experts, while STREAM results are averaged across three random seeds. STREAM exhibits a distribution concentrated in the early phase, whereas human decisions exhibit a noticeable delay. This suggests that human experts typically withhold judgment until distinct pathological symptoms appear. In contrast, STREAM may exploit subtle multimodal patterns that are not consistently recognized by human observers at the same stage. Additional difficulty-stratified analysis in Appendix 5 shows that the relative earliness advantage of STREAM becomes more pronounced for samples requiring longer human observation, which is particularly valuable for early screening of cases in which depression-related behavioral cues are weak or ambiguous.


\paragraph{Detection Evidence.}
The decision evidence recorded by the experts broadly aligns with the multimodal cues emphasized by STREAM. Experts frequently referred to frowning, gaze, reduced mouth movement, downward head posture, and flat or monotonous voice. These observations correspond to the model's high attribution to the eyebrow, eye, mouth, and jaw regions, as well as to acoustic descriptors related to reduced prosodic variation, vocal resonance, and articulatory movement. The full word cloud and keyword analysis are presented in Appendix 5.

Overall, the model-attribution and expert analyses show that STREAM relies on meaningful multimodal depressive patterns.

\section{Conclusion}
In this study, we introduce STREAM, a sentiment-enhanced reinforcement learning framework for early depression detection in social media video streams. STREAM functions as an active decision-maker that dynamically balances earliness and accuracy using GRPO, while also incorporating emotional guidance to retrieve supportive physical cues. Experiments demonstrate that STREAM achieves the best overall performance among the compared methods in both standard accuracy and latency-weighted metrics. 

Furthermore, interpretability analyses and human evaluation provide preliminary evidence that STREAM captures clinically plausible depressive behavioral cues while enabling earlier detection. Consequently, STREAM offers an effective and interpretable solution for automated large-scale mental health screening on social media platforms.

\section*{Acknowledgments}
We thank the anonymous reviewers for their comments and suggestions. This work was supported by the National Natural Science Foundation of China (NSFC) via grant 62576125.

\section{Ethical Statement}

This study was conducted in strict accordance with institutional requirements and international ethical standards and received formal approval from the Medical Ethics Committee of our institution. For model development and evaluation, we used the MUD3 dataset, which is publicly available for academic research. Its creators explicitly state that their work complies with strict Institutional Review Board (IRB) guidelines and incorporates robust privacy protections. Specifically, the dataset provides only \textbf{irreversible non-verbal features}—facial landmarks and low-level acoustic descriptors—thereby preventing any reconstruction of the original videos or the extraction of personally identifiable information. This approach aligns with Principle 1.6 of the ACM Code of Ethics and Professional Conduct, which mandates ``taking precautions to prevent reidentification of anonymized data.'' By basing our study on this dataset, we ensured compliance with the source benchmark and introduced no additional ethical risks or privacy exposure. For the human study only, the corresponding raw videos were accessed under a separate data-use authorization for the MUD3 dataset, in accordance with the approved ethics protocol, and were not used for model training or evaluation. In addition, all collaborating experts signed strict Non-Disclosure Agreements (NDAs), and the evaluation was conducted in a controlled laboratory environment to prevent data leakage. The additional privacy risks associated with access to the raw videos were therefore separately governed through restricted authorization, controlled access, confidentiality safeguards, and institutional oversight. Furthermore, all experts were remunerated at standard professional rates for their contributions.

We want to emphasize that STREAM is not proposed as an autonomous clinical diagnostic tool. Its intended use is early risk screening for research purposes or assisted triage, where predictions are subject to human review, and final medical intervention decisions must be made by qualified psychiatrists based on established clinical standards. Under this deployment scope, the relevant question is not eliminating all false positives, but reducing them relative to prior methods while enabling earlier detection. Our results show that STREAM improves this trade-off over the compared baselines.

\bibliography{aaai2027}


\clearpage
\section*{Appendix}

\subsection{Model Architecture and Implementation Details}

We provide the architectural and training configurations of STREAM below. The released 136-dimensional facial landmark coordinates and 25-dimensional acoustic low-level descriptors are the only source inputs used for computational model training and benchmark evaluation. Raw videos were accessed only for the separately authorized human study. A cross-attention Transformer emotion encoder trained on MAFW maps the facial landmark coordinates and acoustic descriptors into a 256-dimensional frame-level affective representation. The two modalities are first projected into separate 128-dimensional latent spaces and processed using bidirectional audiovisual cross-attention, followed by a shared two-layer Transformer encoder with four attention heads. The resulting visual and acoustic hidden states are concatenated, and the representation before the classification head is extracted using a frozen encoder for all MUD3 samples. This representation is derived entirely from the original audiovisual descriptors and therefore does not constitute an independent source modality. 

STREAM therefore operates on three modality inputs totaling 417 dimensions, without accessing raw MUD3 videos. For the spatial-temporal modeling, the unimodal Transformer encoders and the user-level temporal decoder shared a uniform configuration: the hidden dimension $d$ was set to $256$, the number of attention heads was $4$, and the number of transformer layers was $6$. The Modality Alignment Layer was implemented using a Linear projection layer ($256 \rightarrow 256$), followed by Layer Normalization and a ReLU activation.

Bidirectional audio-visual cross-attention was implemented by using the visual representation as the query over the acoustic representation and vice versa. For emotion-guided cross-attention, the aligned emotional representation was used as the query, while the concatenated visual and acoustic representations served as the keys and values. The two audio-visual cross-attention outputs, the emotion-guided output, and the aligned emotional representation were concatenated and aggregated through an attention-pooling layer to obtain one representation for each video. The resulting video representations were regrouped according to user identity, zero-padded within each mini-batch, and processed by a user-level Transformer decoder. User-level supervised contrastive learning was applied to the pooled video representations, where videos from the same user were treated as positive pairs and videos from different users as negative pairs. 

The model was trained for 30 epochs with a mini-batch size of 8 users, \(K=8\) sampled stopping trajectories, a learnable early-bias coefficient \(\lambda_{\mathrm{early}}\)
initialized to 0.05, an incorrect-prediction penalty \(\gamma=1.0\), and an accuracy-earliness reward coefficient of \(\lambda_{\mathrm{acc}}=0.8\), selected according to the validation performance. The checkpoint achieving the highest validation \(\mathrm{F}_{\mathrm{latency}}\) was selected for final testing. Unlike the baselines, whose stopping behavior is determined by validation-based threshold sweeping, STREAM directly learns its stopping policy through GRPO. For deterministic inference, we selected the binary-action decoding threshold on the validation set; a threshold of 0.5 achieved the highest validation \(\mathrm{F}_{\mathrm{latency}}\) and was therefore fixed for all test-set evaluations. The first positive stopping action was taken as the detection time; if no positive action occurred within the valid user sequence, the user was classified as non-depressed. Padding positions were excluded from all stopping-time and evaluation calculations.

\subsection{Evaluation Metric Formulas}
The metric of \textbf{$\textrm{erde}_o$} is defined as:

\begin{equation}
\textrm{erde}_o(d, k) = \left\{
    \begin{array}{ll}
        c_{fp} & \text{if FP} \\
        c_{fn} & \text{if FN} \\
        lc_o(k) \cdot c_{tp} & \text{if TP} \\
        0 & \text{if TN}
    \end{array}
\right.
\end{equation}

\begin{equation}
lc_o(k) = 1 - \frac{1}{1+e^{k-o}}
\end{equation}
where $c_{fn}=c_{tp}=1$, and $c_{fp}$ represents the proportion of positive cases in the dataset. The parameter $o$ (typically set to 5 or 10) controls the ``deadline" after which the latency cost grows rapidly. 

\begin{table*}[t!]
    \centering
    \setlength{\tabcolsep}{8pt} 
    \begin{tabular}{lcccccc}
        \toprule
        \textbf{Models} & \textbf{F\textsubscript{latency}} ($\uparrow$) & \textbf{Accuracy} ($\uparrow$) & \textbf{Recall} ($\uparrow$) & \textbf{Precision} ($\uparrow$) & \textbf{erde\textsubscript{5}} ($\downarrow$) & \textbf{erde\textsubscript{10}} ($\downarrow$) \\
        \midrule
        STREAM (REINFORCE) & 0.7197 & 0.6919 & 0.8889 & 0.6152 & 0.2435 & 0.2193 \\
        STREAM (PPO) & 0.7131 & 0.6515 & 0.9250 & 0.5914 & 0.2149 & 0.1963 \\
        \midrule
        \textbf{STREAM (GRPO)} & \textbf{0.7509} & \textbf{0.7242} & \textbf{0.9156} & \textbf{0.6419} & \textbf{0.2119} & \textbf{0.1866} \\
        \bottomrule
    \end{tabular}
    \caption{Performance comparison between the proposed GRPO-driven STREAM and other RL methods. All other settings remain identical, and the results are averaged over three independent random seeds.}
    \label{rl_result}
\end{table*}

We also introduce \textbf{$\textrm{F}_\textrm{latency}$}, which is calculated as:
\begin{equation}
F_\textrm{latency}(U) = F_1(U) \cdot \left(1 - \text{median}_{u \in U_\textrm{TP}} P_\textrm{latency}(u)\right)
\end{equation}

\begin{equation}
P_\textrm{latency}(t) = -1 + \frac{2}{1+e^{-p(t-1)}}
\end{equation}
where $U_\textrm{TP}$ is the set of correctly detected depressed users and $t$ denotes the number of videos observed before prediction. The penalty function $P_\textrm{latency}(t)$ increases from 0 to 1, with the steepness parameter $p$ fitted such that the penalty reaches $0.5$ at the median number of videos in the dataset.

\subsection{Reinforcement Learning Design}
Regarding our RL design, we choose GRPO over standard RL (e.g., PPO) for two key reasons. First, \textbf{Memory Efficiency}: optimizing via group relative rewards eliminates the need for a separate value network, drastically reducing memory overhead for long sequential tracking. Second, \textbf{Stable Optimization}: In highly noisy social media streams, accurately predicting future expected rewards is extremely difficult and prone to high variance. GRPO bypasses this by evaluating multiple stopping trajectories for the same user input, computing relative advantages directly—comparing, for instance, an early stopping decision against a delayed one. This eliminates reliance on inaccurate absolute value estimates and provides a much more stable learning signal for optimization. To empirically validate these theoretical advantages, we conduct an ablation study comparing GRPO against standard REINFORCE and PPO baselines, with the results summarized in Table~\ref{rl_result}.


\subsection{Computational Efficiency}
Although STREAM incorporates multiple effective components, it raises no computational efficiency concerns, as most complexity lies in training, while inference uses a lightweight forward path. In practice, STREAM's inference overhead is exceptionally low. \textbf{First, }the input overhead is minimal: the system processes lightweight, low-dimensional features (161-dimensional non-verbal features in total) rather than computationally expensive raw video pixels. \textbf{Second, }the dynamic early-stopping mechanism yields substantial computational savings. As shown in Figure 4 in the main text, STREAM typically halts inference after processing only a few videos, rather than evaluating a user's entire history of hundreds of videos. To quantify this, we measure inference latency on a single A100 40GB GPU and find that processing one user sequence requires only \textbf{600--900 ms} on average across all test users, including the pre-processing time to extract emotional features, thus supporting the practical feasibility of near-real-time assisted screening.

\subsection{Human-Model Analysis}
\subsubsection{Human Evaluation Protocol}
This evaluation is conducted under strict compliance with our \textbf{Institutional Review Board (IRB) guidelines}. Upon signing an \textbf{additional data usage agreement} and obtaining \textbf{official authorization} from the MUD3 dataset, we utilize the video data corresponding to 30 depressed users from its test set strictly for academic research purposes to conduct a human-model comparison. We collaborate with five professional psychiatrists from a specialized psychiatric hospital to serve as human expert annotators. Prior to the evaluation, all participating experts sign \textbf{strict non-disclosure agreements (NDAs)} to ensure user privacy and prevent any data leakage. To further guarantee data security, the entire screening process is performed on \textbf{controlled laboratory computers} with restricted access. The experts are remunerated \textbf{at standard professional hourly rates} for their annotation work. 

During the experiment, the psychiatrists review the user video streams chronologically and are instructed to mark the earliest decision point where they can confidently identify signs of depression, and to document the specific behavioral cues or clinical rationale supporting their judgment, simulating a clinical screening scenario. Five qualified experts independently assessed these cases, and their agreement reached a mean pairwise Pearson Correlation of \textbf{0.73}, indicating strong consistency in relative detection timing.

\subsubsection{Difficulty-Stratified Analysis}

\begin{figure}[h!]
\centering
\includegraphics[width=1.0\linewidth]{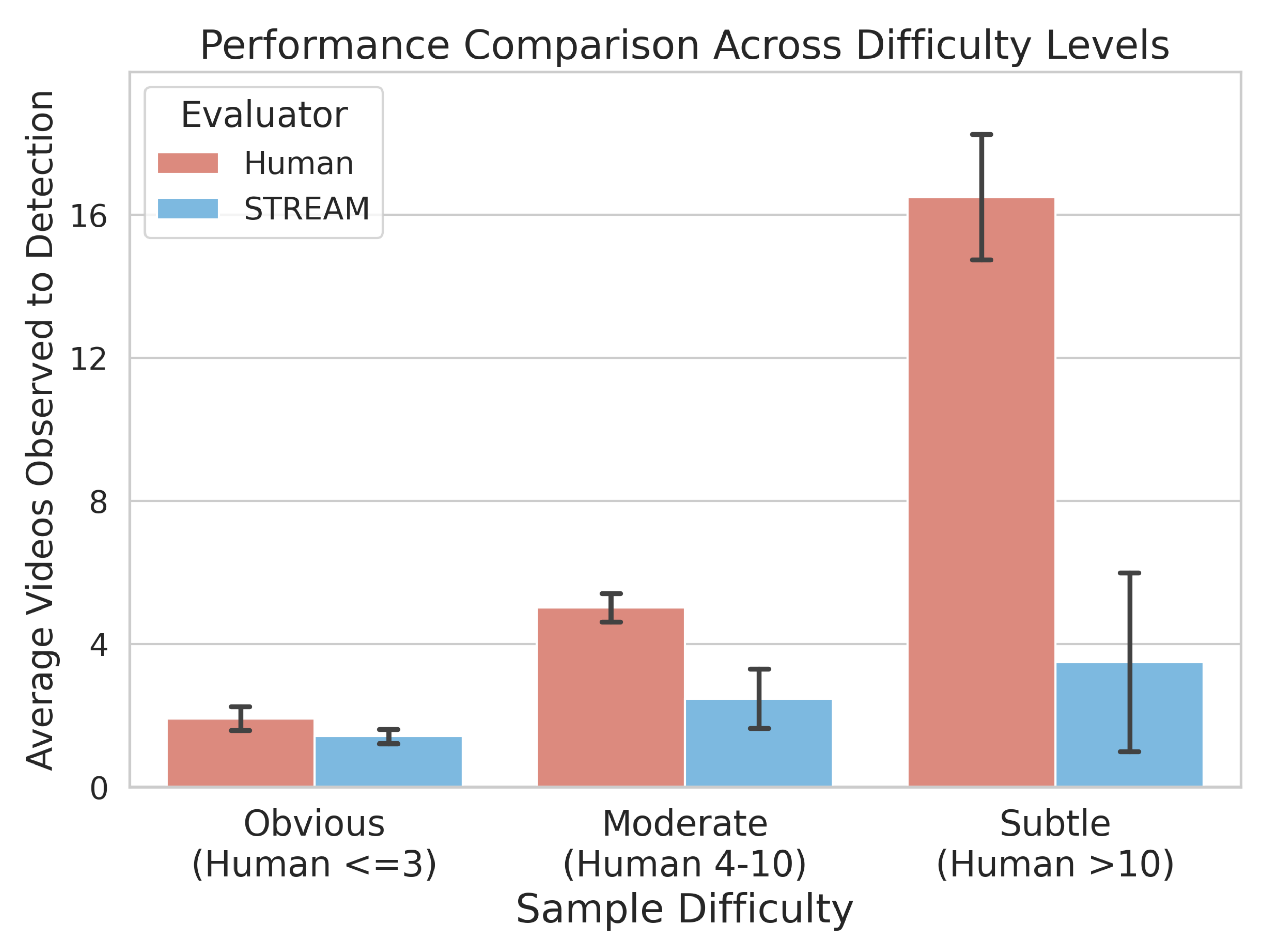}
\caption{Performance comparison across three difficulty levels. }
\label{fig:difficulty}
\end{figure}

To further investigate the effectiveness of our model across different data complexities, we stratify the test samples into \textbf{three difficulty levels} based on human performance: \textbf{\textit{Obvious}} (Human decision $\le$ 3 videos), \textbf{\textit{Moderate}} (Human decision 4-10 videos), and \textbf{\textit{Subtle}} (Human decision $>$ 10 videos). Figure \ref{fig:difficulty} illustrates the average number of videos required for detection across these categories. 

In the \textit{Obvious} category, both the model and humans achieve rapid detection, with STREAM performing slightly faster. However, a marked divergence appears as the difficulty increases. In the \textit{Subtle} category, human experts require an average of over 16 videos to reach a conclusion due to the ambiguity of the signals. Conversely, STREAM maintains a low observation cost, averaging less than 4 videos, even for these hard samples. This demonstrates that the harder the detection becomes for humans, the more substantial the time gain provided by the model. This capability suggests that STREAM successfully identifies subtle patterns in micro-expressions and acoustic features that are not consistently recognized by human observers at the same stage, advancing the intervention timeline where it is most needed.

\subsubsection{Detection Evidence Analysis}
\begin{figure}[h!]
    \centering
    \includegraphics[width=1.0\linewidth]{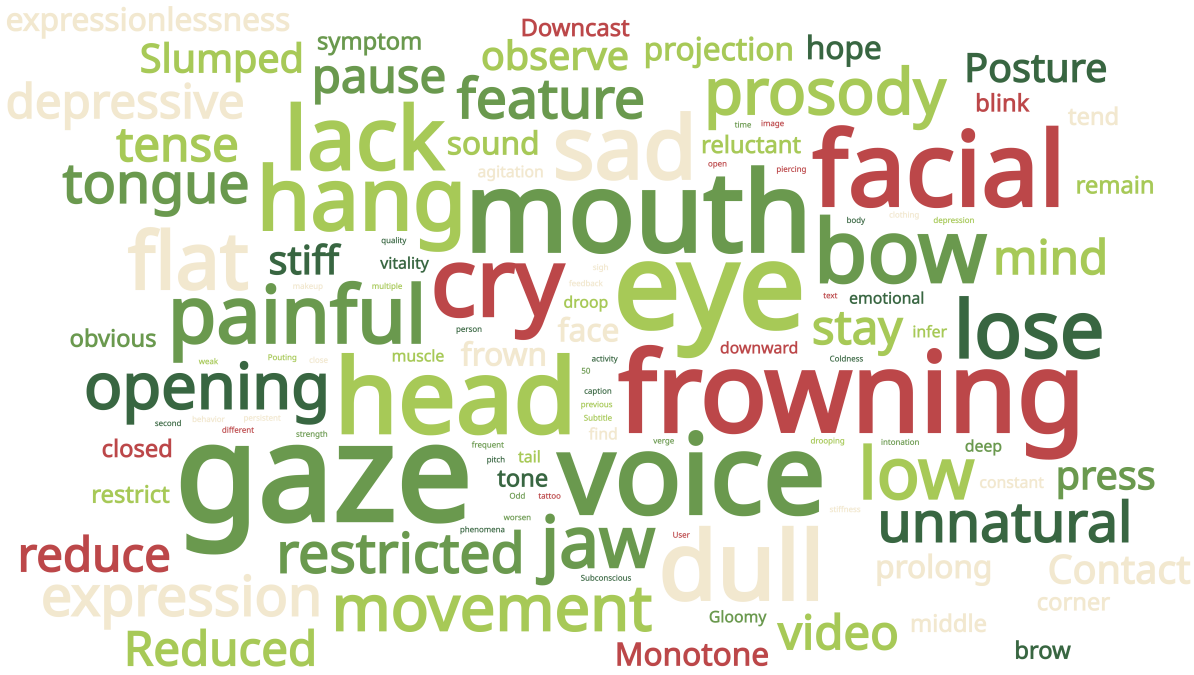} 
    \caption{Word cloud of expert diagnostic evidence. The size of the words corresponds to the frequency of behavioral cues noted by psychiatrists when identifying depression. Prominent terms include \textit{``Frowning"}, \textit{``Gaze"}, \textit{``Mouth"}, \textit{``facial"} and \textit{``Voice"}, highlighting the key non-verbal signals used in clinical screening.}
    \label{fig:wordcloud}
\end{figure}

By aggregating the textual rationales recorded by psychiatrists during the annotation process, we generate a word cloud of the most frequent diagnostic keywords. As shown in Figure \ref{fig:wordcloud}, the behavioral cues prioritized by STREAM in model's interpretability analysis in the main text are highly consistent with the diagnostic evidence emphasized by human experts, providing qualitative support for the clinical interpretability of our model.

Specifically, the prominence of \textit{``Frowning''} and \textit{``Eye''} in the expert notes corroborates our finding that the eyebrow and eye regions exhibit high sensitivity density (Figure 3(c) in the main text), serving as critical indicators for sadness. Similarly, the frequent mention of \textit{``Mouth''} aligns closely with the model's attention distribution, where the mouth region contributes the highest total impact, capturing signs of reduced lip movement. Furthermore, terms like \textit{``Bow''} and \textit{``Head''} relate directly to the model's reliance on jawline coordinate shifts to detect the downward-gazing posture.

In the acoustic domain, experts frequently cite \textit{``Flat''}, \textit{``Low''}, \textit{``Dull''}, and \textit{``Monotone''} voice. This qualitative description corresponds precisely with the specific acoustic descriptors prioritized by STREAM (Figure 3(d) in the main text), such as low F1 frequency and high F1 bandwidth, which physically characterize the limited jaw opening and lack of resonance associated with a \textit{``tense''} or \textit{``dull''} voice.

Collectively, human experts and STREAM emphasize a similar set of behavioral cues associated with depression. This alignment provides preliminary evidence that STREAM captures clinically depressive patterns and may serve as an interpretable auxiliary tool for mental health screening.

\subsection{Societal Implications}

STREAM is a research prototype for studying the trade-off between detection accuracy and observation earliness in longitudinal social-media video streams. Its potential value lies in supporting, rather than replacing, human judgment. Under explicit user consent and qualified human review, earlier risk estimates could help prioritize limited supporting resources, identify cases that may benefit from additional attention, or offer voluntary information about mental-health support. Any real-world use, however, would constitute a socio-technical intervention whose impact depends not only on model performance, but also on the surrounding clinical, organizational, and governance processes.

\begin{itemize}
    \item \textbf{For users and care providers:}
    STREAM may assist human reviewers in identifying longitudinal behavioral changes that warrant further assessment. Such estimates should be treated only as preliminary risk signals, not as clinical diagnoses or evidence that depression is present or absent. Users should retain access to support independently of the model output, and any subsequent assessment or intervention should be conducted by qualified professionals.

    \item \textbf{For social-media platforms and public-health organizations:}
    With appropriate consent and oversight, early risk estimates could help route voluntary support resources or prioritize human review. Model outputs should not directly trigger content moderation, account restrictions, law-enforcement contact, eligibility decisions, or medical action. In particular, mental-health risk screening should remain clearly separated from punitive or surveillance-oriented platform functions.

    \item \textbf{For regulators and the research community:}
    STREAM provides a testbed for studying accuracy--earliness trade-offs, dynamic stopping policies, and multimodal evidence in high-impact sequential decision systems. Its attribution and human-comparison analyses may inform hypotheses and evaluation protocols, but they should not be interpreted as clinical validation or as proof that the model has identified causal behavioral markers. Broader evidence from prospective, cross-platform, and subgroup-aware studies is required before practical use.
\end{itemize}

The principal risks arise from both incorrect predictions and the sensitivity of the inferred attribute. A false positive may stigmatize a user, disclose an unwanted mental-health inference, or lead to unnecessary contact. A false negative may create false reassurance or delay appropriate support. These risks cannot be addressed solely by optimizing aggregate accuracy or latency metrics; deployment decisions must consider the context-dependent costs of both error types, calibrated operating points, and the consequences of downstream actions. Users should be able to contest or opt out of sensitive inferences, and every alert should remain subject to human assessment.

Finally, STREAM uses facial landmarks and acoustic descriptors rather than textual content or raw video during model training, which reduces direct inspection of users' videos. Accordingly, STREAM should be regarded as a research framework for carefully governed, human-reviewed screening studies, rather than an autonomous diagnostic, moderation, surveillance, or intervention system.

\subsection{Limitation}
The limited availability of task-specific public datasets remains a constraint of current MEDD research. We acknowledge that evaluating STREAM across multiple social media platforms would be ideal to fully demonstrate its generalization. However, for dynamic multimodal early depression detection, MUD3 is, to our knowledge, the only public benchmark that supports dynamic sequential prediction, which is sourced from TikTok. To mitigate these platform-specific biases and improve cross-platform applicability, STREAM strictly relies on universal low-level non-verbal features—136-dimensional facial landmarks and 25-dimensional acoustic LLDs—rather than platform-dependent metadata. These physical signals are widely recognized as \textbf{cross-platform standard features} in this domain. We look forward to the development of cross-platform datasets in the future, and we believe our method can be adapted to other video-centric social media environments with minimal effort.

The human evaluation was intentionally restricted to depressed users because its objective was to compare the earliest point at which STREAM and psychiatrists identified depression-related cues, rather than to assess diagnostic accuracy. For non-depressed users, no valid ``earliest detection'' point exists, requiring experts to review each user’s entire, lengthy, video history without a positive decision endpoint. Given the large number of videos per user, such an evaluation would impose a substantial workload and prohibitive time cost on the participating psychiatrists. Consequently, this evaluation cannot measure specificity, false-positive behavior, or clinical diagnostic performance, and should be interpreted solely as an analysis of detection earliness and evidence consistency on positive cases.

\end{document}